\documentclass[10pt,letterpaper]{article}
\usepackage[left=1.05in,right=1.05in,top=.70in,bottom=.77in,footskip=23pt]{geometry}
\usepackage{fontspec}
\usepackage{amsmath,graphicx,xcolor,tcolorbox,caption,fancyhdr}
\usepackage[colorlinks,allcolors=linkblue,pdfdisplaydoctitle]{hyperref}
\definecolor{ink}{HTML}{1C2B34}
\definecolor{linkblue}{HTML}{314D9A}
\definecolor{quiet}{HTML}{515969}
\definecolor{rulegray}{HTML}{CBD1DB}
\definecolor{abstractfill}{HTML}{F1F4F6}
\hypersetup{pdftitle={Where Should VLA Policies Take Over? Learning Capability Regions for Handoff State Selection},pdfauthor={Anonymous authors}}
\usepackage{amssymb,booktabs,multirow,array,tabularx,subcaption,placeins,enumitem,xspace}
\usepackage[numbers,sort&compress]{natbib}
\usepackage{titlesec,fix-cm}
\usepackage[normalem]{ulem}
\usetikzlibrary{arrows.meta,positioning}
\newcommand{\pihalf}{\ensuremath{\pi_{0.5}}}

\newcolumntype{L}{>{\raggedright\arraybackslash}X}
\DeclareMathOperator*{\argmax}{arg\,max}
\newcounter{samplingalgorithm}
\newcommand{\solidcircled}[1]{\tikz[baseline=(char.base)]{\node[circle,fill=ink,text=white,inner sep=1pt] (char) {#1};}}
\newcommand{\BeforeInlineTable}{\par\addvspace{\intextsep}\noindent}
\newcommand{\AfterInlineTable}{\par\addvspace{\intextsep}}
\newcommand{\KeepSectionSpace}[1]{\par\begingroup\dimen0=\pagegoal\advance\dimen0 by -\pagetotal\ifdim\dimen0<#1\relax\newpage\fi\endgroup}
\titleformat{\section}{\Large\sffamily\bfseries\color{ink}}{\color{linkblue}\thesection}{.65em}{}
\titleformat{\subsection}{\large\sffamily\bfseries\color{ink}}{\thesubsection}{.65em}{}
\titlespacing*{\section}{0pt}{2.1ex plus .6ex minus .3ex}{.65ex}
\titlespacing*{\subsection}{0pt}{1.65ex plus .4ex minus .25ex}{.45ex}
\fancypagestyle{cover}{\fancyhf{}\fancyfoot[C]{\small\color{quiet}\thepage}}
\AtBeginDocument{\frenchspacing\raggedbottom\clubpenalty=10000\widowpenalty=10000}

\begin{document}
\thispagestyle{cover}
\hypersetup{pdfauthor={Xu Han, Ziyi Liu, Xin Liu, Tao Li, Qichen Tan, Zhijun Li}}
\begingroup\setlength{\parindent}{0pt}

\noindent\begin{minipage}[c]{.44\linewidth}
\includegraphics[width=120pt]{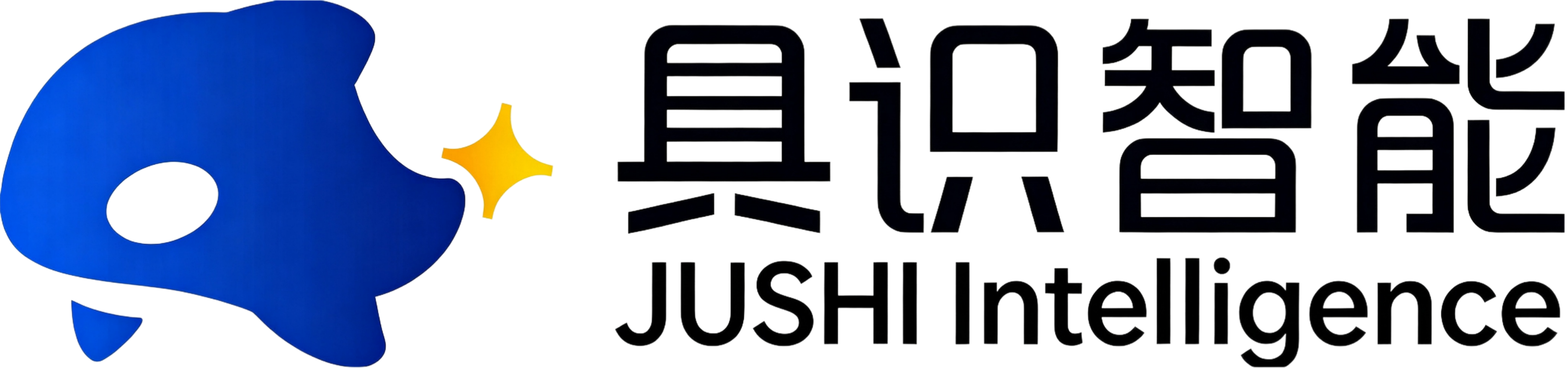}
\end{minipage}\par
\vspace{17pt}
{\sffamily\bfseries\fontsize{20}{24}\selectfont\color{ink}Where Should VLA Policies Take Over?\par}
\vspace{4pt}
{\sffamily\bfseries\fontsize{15}{18.5}\selectfont\color{ink}Learning Capability Regions for Handoff State Selection\par}
\vspace{9pt}{\color{rulegray}\hrule height .45pt}
\vspace{10pt}
{\sffamily\bfseries\fontsize{9.6}{12}\selectfont\color{ink}Xu Han, Ziyi Liu\textsuperscript{\ensuremath{\dagger}}, Xin Liu, Tao Li, Qichen Tan, Zhijun Li\textsuperscript{\ensuremath{\dagger}}\par}
\vspace{5pt}
{\fontsize{10}{12}\selectfont\color{quiet}\raisebox{-2.5pt}{\includegraphics[height=12pt]{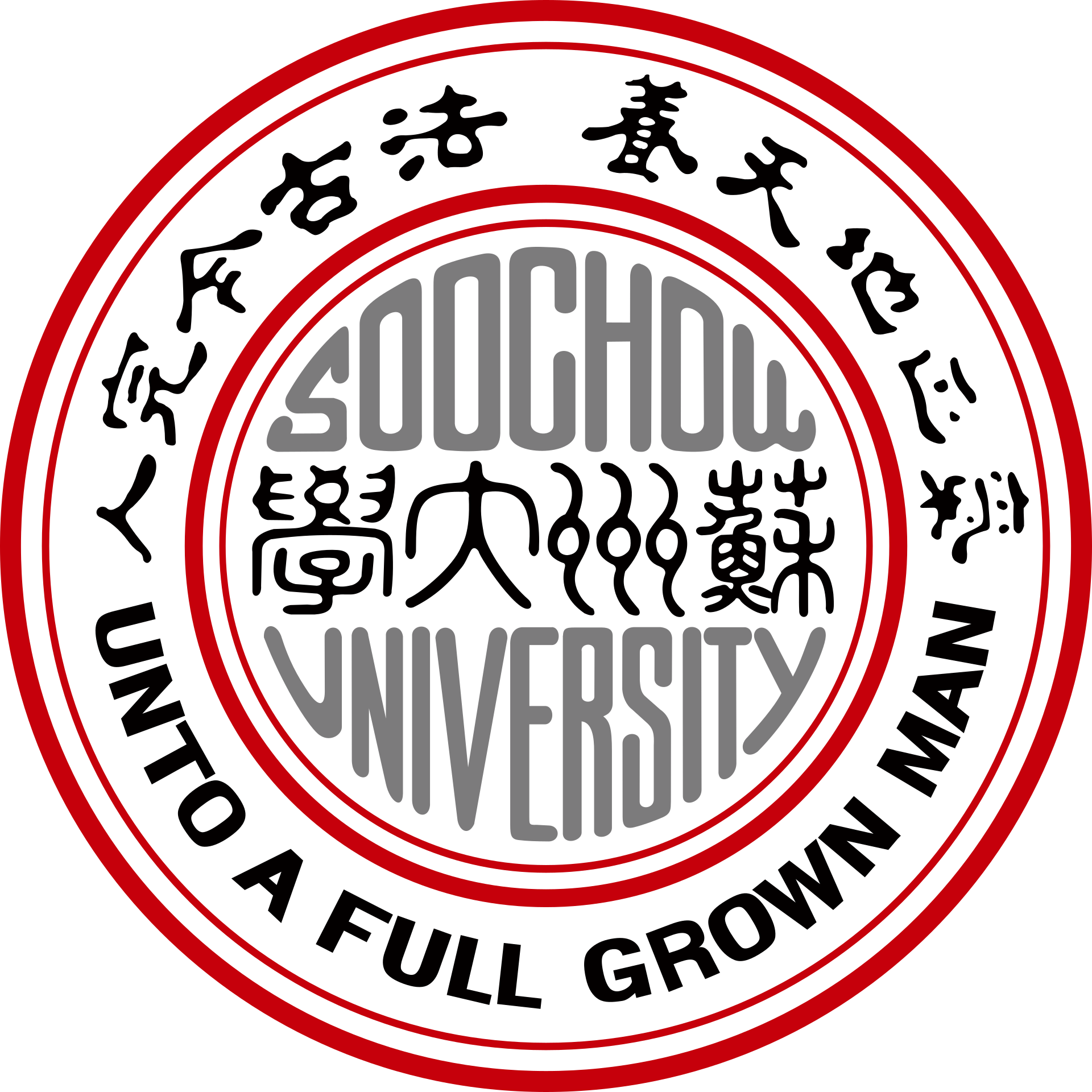}}\hspace{5pt}Soochow University\par}
\vspace{6pt}
{\fontsize{8.1}{10.5}\selectfont\color{quiet}
First author\quad \href{mailto:20254058004@stu.suda.edu.cn}{\textbf{20254058004@stu.suda.edu.cn}} (Xu Han)\par
\vspace{2pt}
\textsuperscript{\ensuremath{\dagger}}Corresponding authors\quad \href{mailto:liuziyi@suda.edu.cn}{\textbf{liuziyi@suda.edu.cn}} (Ziyi Liu)\quad \href{mailto:lizhijun_os@hit.edu.cn}{\textbf{lizhijun\_os@hit.edu.cn}} (Zhijun Li)\par}
\vspace{9pt}
{\sffamily\bfseries\fontsize{9.2}{11.5}\selectfont
\href{https://mr-hanxu.github.io/VLA-Handoff/}{\raisebox{-.6pt}{\tikz[x=1pt,y=1pt,line width=.45pt]{\draw (0,0) circle (3.5);\draw (0,0) ellipse (1.5 and 3.5);\draw (-3.5,0)--(3.5,0);}}\hspace{4pt}Project Page}\hspace{8pt}{\color{rulegray}\textbar}\hspace{8pt}\href{https://github.com/Mr-HAnXu/VLA-Handoff-Project}{\raisebox{-.6pt}{\tikz[x=1pt,y=1pt,line width=.65pt,line cap=round,line join=round]{\draw (2,0)--(0,2.5)--(2,5);\draw (8,0)--(10,2.5)--(8,5);\draw (6,6)--(4,-1);}}\hspace{4pt}Code}\par}
\vspace{10pt}
\begin{tcolorbox}[width=\linewidth,colframe=abstractfill,colback=abstractfill,boxrule=0pt,arc=6pt,outer arc=6pt,boxsep=0pt,left=13pt,right=13pt,top=10pt,bottom=11pt,before skip=0pt,after skip=0pt]
{\sffamily\bfseries\fontsize{8.1}{10}\selectfont\color{quiet}A B S T R A C T\par}
\vspace{5pt}
{\color{ink}\fontsize{10.3}{12.8}\selectfont A motion controller may reach several poses near an object, but a frozen Vision--Language--Action (VLA) policy can grasp reliably from some and fail from others. We study how to select a handoff pose suited to the downstream policy's grasp capability. Controlled rollouts support task-conditioned capability regions. Grasp success varies across positions, with favorable outcomes extending to neighboring poses and persisting under additional policy seeds at selected locations. We train a capability scorer on grasp outcomes recorded after verified arrival. A cross-attention head combines frozen visual and language features with robot state and candidate pose commands, and learns from classification and pairwise ranking losses. The scorer ranks candidates before execution. The motion controller then approaches the highest-scoring pose and transfers control to the frozen VLA after verifying arrival. Across ten fixed LIBERO-Object swap scenes, capability-guided handoff achieves full-task success rates of 86.2\%, 55.0\%, and 37.0\% with $\pi_{0.5}$, OpenVLA-OFT, and GR00T N1.7, respectively, exceeding fixed-center handoff and pure VLA execution. Relative to historical best fixed points, it achieves higher grasp success with small differences in full-task performance, consistent with its grasp-supervised objective. The scorer also ranks and selects useful handoff positions across new scene initializations, including previously unlabeled positions.
\par}
\end{tcolorbox}
\vspace{18pt}
\begin{minipage}{\linewidth}
\includegraphics[width=\linewidth]{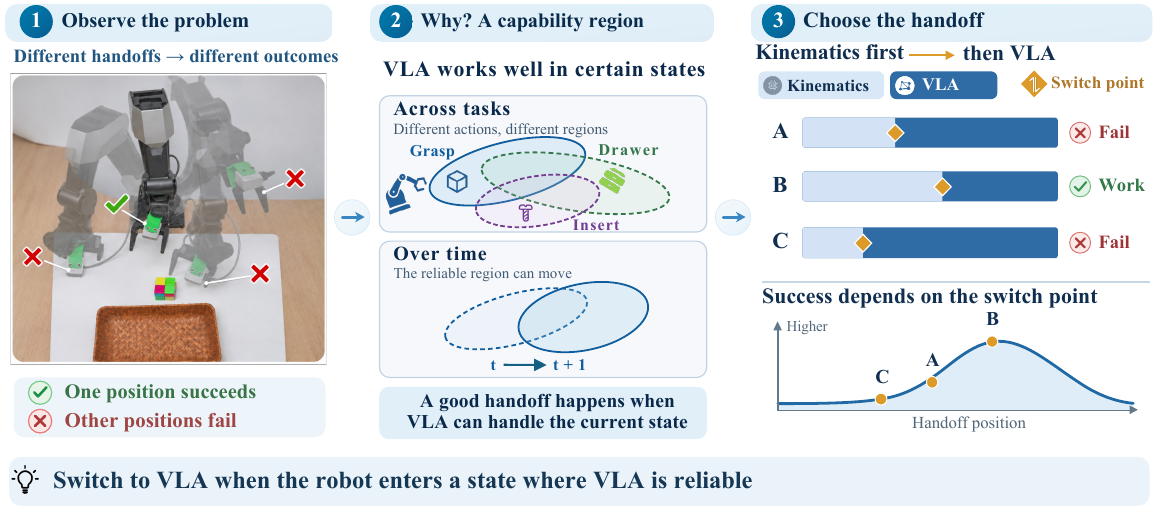}
\captionsetup{hypcap=false,font=small,labelfont={sf,bf,color=ink},labelsep=period,skip=7pt,margin=6pt}
\captionof{figure}{\textbf{Where should a frozen VLA take over?} (1) Reachable handoff positions can yield different grasp outcomes. (2) The capability-region hypothesis links reliable execution to states conditioned on the task and execution context. (3) Selecting a suitable endpoint allows motion control to hand over to the VLA from a favorable state. Regions, temporal changes, and the success curve are conceptual illustrations.}
\label{fig:capability-hypothesis}\end{minipage}

\endgroup\clearpage
\section{Introduction}
\label{sec:intro}

When a robot is instructed to grasp an object, a motion controller can first move it near the target before a \textit{Vision-Language-Action (VLA)} policy takes over to perform the manipulation.
The endpoint reached by the motion controller affects the robot's posture, camera viewpoint, and gripper-to-object geometry at handoff.
Although multiple endpoints are geometrically reachable, the same frozen policy can grasp reliably from some and repeatedly fail from others.
This difference reveals a gap between the robot's reachable space and the states from which the policy can reliably grasp the target.
Thus, geometric reachability alone is insufficient for selecting where motion control should end.
In this work, we study how to select a reachable endpoint that best matches the manipulation capability of a given frozen VLA.

Recent VLA policies generate robot actions from visual observations, language instructions, and robot states~\cite{pi05}.
Existing methods incorporate spatial affordances into action generation~\cite{rtaffordance,coavla} or coordinate different controllers and skills through task and motion planning~\cite{tasp,tamper,orchestration}.
Related studies evaluate grasp feasibility and skill execution conditions~\cite{fpte,executionranking,saycan,compositional,visualpreconditions}, while failure prediction methods estimate execution outcomes from policy behavior and observations~\cite{safe,vlafail,foresightfailure,vlacalibration,vlaconf}.
When motion control precedes a frozen policy, endpoint selection requires comparing the states from which that policy will begin manipulation.
Conventional reachability checks determine whether the robot can arrive at an endpoint, but do not measure whether the downstream policy can complete the intended manipulation from the resulting state.
Likewise, evaluating a policy during execution does not directly compare alternative endpoints before handoff.

We investigate this problem by examining how grasp success varies across reachable endpoints.
We hypothesize that a frozen policy exhibits task-conditioned capability regions, where grasp success is relatively high for a given policy and task.
Figure~\ref{fig:capability-hypothesis} illustrates this hypothesis.
We test it through controlled rollouts in two fixed scenes.
In one scene, the motion controller reaches all 45 sampled endpoints, but the policy succeeds in all four grasp trials at ten endpoints and fails in all four trials at thirty-two others.
Across both scenes, all 360 approach trials reach their commanded endpoints, while subsequent grasp success varies substantially.
Additional experiments show that favorable outcomes can extend to neighboring endpoints and remain consistent under additional policy seeds at selected locations.
These observations provide evidence of capability regions in the tested scenes and show that geometric reachability alone cannot identify suitable handoff endpoints.

Identifying capability regions introduces two challenges:
\solidcircled{1} \uline{Grasp success depends on the task, observed scene, robot state, and the policy's learned behavior.} Geometric properties alone cannot capture these factors or reliably distinguish promising endpoints.
\solidcircled{2} \uline{Grasp success is only observed after execution. }Testing every candidate endpoint requires repeated rollouts, making online selection expensive. A practical solution must therefore estimate grasp success using information available before handoff.

\textbf{Our method.} To address these challenges, we propose \textit{capability-guided handoff}, which learns to predict grasp success from recorded execution outcomes and selects reachable endpoints accordingly.

The capability scorer takes visual observations, task instructions, robot state, and candidate pose commands as inputs.
A frozen encoder extracts visual and language features, and a trainable cross-attention head combines this context with each candidate to estimate post-arrival grasp success.

We train the scorer on grasp outcomes recorded after verified arrival.
Classification fits the empirical grasp success rates, and success-difference-weighted pairwise ranking favors candidates with better observed outcomes.
At deployment, the scorer compares endpoints without running the VLA from each one.

The scorer ranks candidate endpoints before execution. The motion controller checks the highest-scoring command for reachability and executes the approach.
Control transfers to the frozen VLA only after arrival is verified.

Our contributions are:

\begin{itemize}[leftmargin=0.6cm]
    \item We investigate how reachable handoff endpoints affect the grasp success of frozen VLA policies. Controlled rollouts provide empirical evidence of task-conditioned capability regions, including substantial spatial differences in grasp success and local consistency at selected endpoints.
    \item We propose capability-guided handoff, which learns to predict grasp capability from recorded execution outcomes and ranks reachable endpoints using visual observations, task instructions, robot state, and candidate pose commands, without modifying the downstream policy.
    \item We evaluate our method across three VLA policies and ten LIBERO-Object swap scenes, showing improvements over fixed-center handoff and pure VLA execution. Relative to historical best fixed points, learned selection achieves higher grasp success and small full-task differences in these scenes, consistent with its grasp-success training target.
\end{itemize}

\section{Related Work}
\label{sec:related}

\subsection{Vision-Language-Action Models}
VLA models map visual observations, language instructions, and robot states to actions. RT-1 and RT-2 use transformers for language-conditioned robotic control~\cite{rt1,rt2}, while OpenVLA and Octo learn general-purpose manipulation from diverse robot demonstrations~\cite{openvla,octo}. CogACT and RDT-1B generate actions through diffusion~\cite{cogact,rdt1b}, while $\pi_0$ and \pihalf{} use flow-based models~\cite{pi0,pi05}. SpatialVLA introduces spatial representations, and SmolVLA and OpenVLA-OFT emphasize efficient action generation and adaptation~\cite{spatialvla,smolvla,openvlaoft}. CoT-VLA predicts future visual subgoals before generating action sequences~\cite{cotvla}. We hold the policy fixed and select the state from which it begins manipulation.

\subsection{Motion Planning and Control}
VoxPoser constructs 3D value maps for language-guided manipulation, and ReKep expresses spatial relations as keypoint constraints for subgoal and path optimization~\cite{voxposer,rekep}. Harness VLA and SkipVLA coordinate analytic controllers with learned actions~\cite{harnessvla,skipvla}, while MPVI integrates navigation planning with manipulation~\cite{mpvi}. SwitchVLA and hierarchical orchestration methods manage control transitions~\cite{switchvla,orchestration}, and VLSA uses control barrier functions for action safety~\cite{vlsa}. AFI uses spatial affordance fields to recover from stalled VLA execution~\cite{afi}. SkipVLA is especially close to our setting because it predicts hover poses for frozen-policy execution. Our endpoint selection uses grasp outcomes recorded after verified arrival to assess the downstream policy's capability.

\subsection{Learned Feasibility Assessment}
Learned evaluators predict whether robotic skills or actions will succeed. SayCan combines skill values with language-based planning, while effectiveness constraints and visual preconditions describe when skills apply~\cite{saycan,compositional,visualpreconditions}. V-GPS and FM-Steer use value-guided action selection~\cite{vgps,fmsteer}, while RoboMonkey verifies sampled actions~\cite{robomonkey}. Failure predictors estimate execution risk from policy signals, world-model representations, or temporal observations~\cite{safe,vlafail,foresightfailure,sentinel}. BOKBO studies verification-based abstention~\cite{bokbo}. Our prediction concerns post-arrival grasp success under a candidate handoff command. Evaluating this quantity before manipulation lets the robot compare endpoints without executing each candidate.

\section{Problem Formulation}
\label{sec:preliminaries}

\paragraph{Task and inputs.}
We consider manipulation with a frozen VLA policy $\pi$. The task condition $c$ specifies the instruction and grasp stage. Before execution, camera observations $o$, measured robot state $q$, and a candidate pose command $a\in\mathcal A$ form $x_a=(o,q,a)$, where $\mathcal A$ is defined in the robot-base frame.

\paragraph{Execution and outcomes.}
The motion controller approaches $a$ and transfers control after verified arrival at the actual robot and scene state $s$. Under a fixed continuation protocol $\mathcal P$, the VLA produces a target-grasp outcome $y\in\{0,1\}$. We distinguish successful arrival, post-arrival grasp success, and full-task completion; approach failures receive no grasp-continuation label.

\paragraph{Objective.}
Given recorded execution outcomes, select a candidate that maximizes the likelihood of successful grasping after arrival, using only information available before execution and without testing each candidate through VLA rollouts.

\section{Capability Regions Study}
\label{sec:region}
\subsection{Capability-Region Hypothesis}
We hypothesize that, for a fixed task and continuation protocol, a frozen VLA has capability regions: reachable handoff states with relatively high target-grasp success. Using the notation in Sec.~\ref{sec:preliminaries}, we define grasp capability:
\begin{equation}
p_\pi(s,c)=\Pr(\text{grasp success}\mid s,c;\pi,\mathcal P),
\label{eq:state-capability}
\end{equation}
where the probability is over execution stochasticity under $\mathcal P$.

Changing the handoff position changes the gripper--object geometry, arm configuration, and wrist-camera viewpoint. These determine the observations and robot state presented to the VLA when manipulation begins. Two reachable endpoints can therefore pose different execution conditions even for the same instruction and target object. Height changes the viewing angle and approach geometry, while horizontal displacement changes alignment with the target. Both affect the conditions under which the policy must grasp.

Let $\mathcal S_{\mathrm{reach}}$ denote the handoff states reachable by the motion controller in the current scene. For a success threshold $\tau\in(0,1)$, the capability region is:
\[
\mathcal C_{\pi,c}(\tau)
=\{s\in\mathcal S_{\mathrm{reach}}:p_\pi(s,c)\geq\tau\}.
\]
Geometric reachability determines whether a state belongs to $\mathcal S_{\mathrm{reach}}$. Membership in $\mathcal C_{\pi,c}(\tau)$ also depends on the policy's grasp capability. A reachable state may be favorable for one policy or task and unfavorable for another. The threshold defines a high-capability region conceptually. The selection procedure in Sec.~\ref{sec:method} instead ranks candidates by relative scores.

Capability depends on the full robot and scene state $s$. Spatial plots describe its variation with handoff position while holding the scene, gripper orientation, and approach protocol fixed. Nearby positions may share favorable viewing and grasp geometry, but changes in visibility or alignment can also produce different outcomes. We therefore examine both variation across the workspace and behavior within local neighborhoods.

Before execution, the robot observes the candidate description $x_a=(o,q,a)$, while the eventual handoff state $s$ is still unknown. Selecting a command thus requires predicting its expected post-arrival grasp outcome. Section~\ref{sec:method} develops a scorer for this purpose.

\subsection{Spatial Variation in Grasp Capability}
\label{sec:controlled-evidence}
We studied alphabet soup and ketchup in two fixed task--scene pairs. A $3\times5\times3$ workspace grid provided 45 cell centers at three heights. Refining six cells with eight quarter-cell offsets each yielded 93 handoff positions per task. Every position was evaluated with four shared policy seeds, a downward gripper orientation, and the same grasp criterion and continuation budget.

\begin{figure}[!htb]
\centering
\begin{subfigure}[t]{.85\linewidth}
\centering
\includegraphics[width=\linewidth]{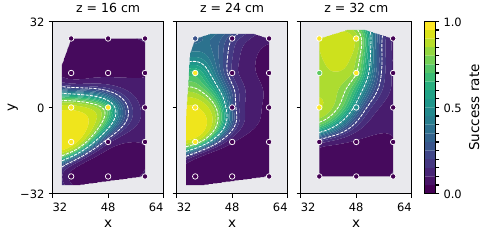}
\caption{Alphabet soup.}
\label{fig:region-soup}
\end{subfigure}
\par\vspace{2pt}
\begin{subfigure}[t]{.85\linewidth}
\centering
\includegraphics[width=\linewidth]{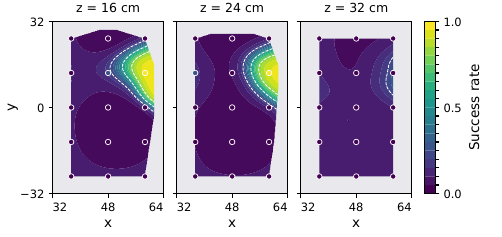}
\caption{Ketchup.}
\label{fig:region-ketchup}
\end{subfigure}
\caption{Grasp capability across handoff positions and heights for (a) alphabet soup and (b) ketchup. Points report success over four policy seeds. Coordinates are in cm. Shading and dashed contours show an exploratory fit, while gray areas lie outside sampled support.}
\label{fig:region}
\end{figure}

Figure~\ref{fig:region} shows variation both within horizontal planes and across heights. Favorable outcomes concentrated at smaller $x$ for alphabet soup and at larger $x$ and positive $y$ for ketchup. For ketchup, this favorable pattern weakened at 32\,cm, showing why handoff selection must consider horizontal position and height together.

Local refinement revealed favorable neighborhoods as well as abrupt changes. Around one 4/4 coarse position per task, seven of eight neighbors also achieved 4/4. Yet one 0/4 ketchup position had two 4/4 neighbors, so proximity alone did not ensure similar grasp capability. These observations make handoff location a consequential choice among reachable positions. \textit{Spatial sampling and grasp-evaluation protocols are provided in the Supplementary Materials.}

\begin{figure*}[!t]
\centering
\includegraphics[width=\textwidth]{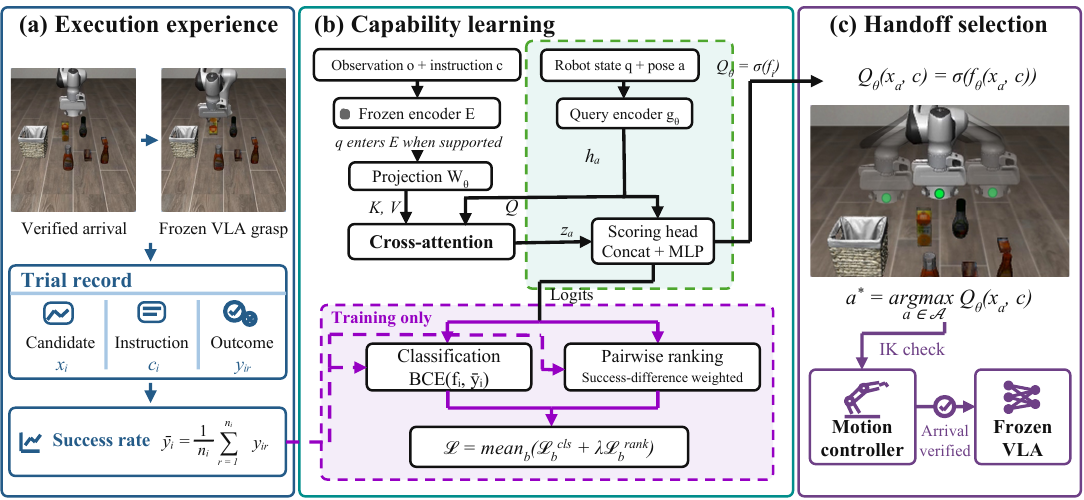}
\caption{Capability-guided handoff framework. (a) Verified-arrival rollouts provide candidate descriptions and grasp outcomes. (b) A candidate-conditioned scorer learns from empirical success rates through classification and within-scene ranking. (c) The controller approaches the highest-scoring pose and transfers control to the frozen VLA after arrival verification.}
\label{fig:pipeline}
\end{figure*}
\section{Capability-Guided Handoff}
\label{sec:method}
Capability-guided handoff learns policy-specific scores from recorded grasp outcomes, then uses them to select a pose before the VLA takes control (Fig.~\ref{fig:pipeline}).

\subsection{Execution Data and Labels}
The state-level quantity $p_\pi(s,c)$ describes grasp capability after arrival. To choose a command beforehand, the scorer predicts that outcome from $x_a=(o,q,a)$:
\begin{equation}
\begin{aligned}
Q(x_a,c)=\Pr\bigl(&\text{grasp success}\mid x_a,c,\\
&\text{verified arrival};\pi,\mathcal P\bigr),
\end{aligned}
\label{eq:capability}
\end{equation}
for a fixed policy $\pi$ and continuation protocol $\mathcal P$. Both classification and ranking use post-arrival grasp success as supervision. Approach, transport, and full-task outcomes are not training targets for the scorer. 

We collect candidate handoff poses through coarse-to-fine sampling. Policy-specific refinement rules balance successful cells, differences between neighboring cells, and workspace coverage. Refining all 45 coarse cells gives the deployment pool of 405 candidate poses.

After verified arrival, the frozen VLA attempts a grasp under the fixed continuation protocol. A stable grasp requires both fingers to contact only the target, with no nonrobot support or contact between the target and other objects, and a lift of at least 0.03\,m above its pre-approach height. These conditions must hold for five consecutive observations without other prohibited robot contact. For candidate $i$, the binary outcomes $y_{ir}\in\{0,1\}$ of $n_i$ eligible continuations yield the empirical success rate $\bar y_i=n_i^{-1}\sum_{r=1}^{n_i}y_{ir}$. Combining this rate with the candidate description $x_i$ and task condition $c_i$ gives $\mathcal D=\{(x_i,c_i,\bar y_i)\}$. \textit{Candidate-sampling procedures and label-collection details are provided in the Supplementary Materials.}

\subsection{Candidate-Conditioned Capability Scoring}
For each VLA, a frozen encoder extracts context tokens $H=E(o,c,q)$ from observations and instructions, including proprioception when supported. A numeric branch encodes the measured pre-execution arm and gripper joints together with the candidate position and orientation commands in the robot-base frame. The scorer receives no simulator object poses, contact flags, task-identity one-hot codes, or future outcomes. Simulator ground truth is used separately to label outcomes and control downstream transport.

The numeric branch produces a candidate query $h_a$ that attends to the shared context:
\begin{equation}
\begin{aligned}
h_a&=g_\theta(q,a),\qquad V=W_\theta H,\\
z_a&=\operatorname{Attn}_\theta(h_a,V,V),\\
f_\theta(x_a,c)&=\operatorname{MLP}_\theta([h_a;z_a]).
\end{aligned}
\label{eq:observable-head}
\end{equation}
Here, $\theta$ denotes the trainable scorer parameters and $[\cdot;\cdot]$ denotes concatenation. The projections, attention module, and output head are trained while the encoder remains frozen. Applying a sigmoid gives $Q_\theta(x_a,c)=\sigma(f_\theta(x_a,c))$. At deployment, a single prespecified head ranks candidates by these scores, which are not calibrated success probabilities.

\subsection{Training Objectives}
Classification fits empirical success rates, while ranking favors candidates with higher observed success. For task--scene group $b$, let $I_b$ index its candidates, $f_i=f_\theta(x_i,c_i)$, and $\delta_{ij}=\bar y_i-\bar y_j$. Ranking uses pairs $\mathcal R_b=\{(i,j)\in I_b\times I_b:\delta_{ij}>0\}$. Across $B$ groups, the training objective is:
\begingroup
\interdisplaylinepenalty=10000
\begin{align}
\mathcal L_b^{\mathrm{cls}}&=\frac{1}{|I_b|}\sum_{i\in I_b}\operatorname{BCE}(f_i,\bar y_i),\notag\\
\mathcal L_b^{\mathrm{rank}}&=\frac{\sum_{(i,j)\in\mathcal R_b}\delta_{ij}\operatorname{softplus}(f_j-f_i)}{\sum_{(i,j)\in\mathcal R_b}\delta_{ij}},\notag\\
\mathcal L&=\frac{1}{B}\sum_{b=1}^{B}\left(\mathcal L_b^{\mathrm{cls}}+\lambda\mathcal L_b^{\mathrm{rank}}\right).
\label{eq:loss}
\end{align}
\endgroup
BCE uses logits and empirical success rates as soft targets, and $\lambda$ controls the ranking weight. Candidate pairs contribute in proportion to their success-rate difference. The ranking term is zero when $\mathcal R_b$ is empty. Averaging over groups gives each task equal weight in the fixed-scene collections.

\begin{table*}[!t]
\centering
\caption{Stage success rates (\%) with 500 executions per policy--method pair. Cap., Hist. best, and Top20 random denote capability-guided, historical-best, and top-20\% random selection. Brackets give percentage-point changes from pure VLA. Bold marks within-policy maxima for each metric, including ties. Dashes denote inapplicable stages.}
\label{tab:overall}
\fontsize{8}{9.4}\selectfont
\setlength{\tabcolsep}{0.7pt}
\renewcommand{\arraystretch}{1.18}
\resizebox{\linewidth}{!}{\begin{tabular*}{495pt}{@{\extracolsep{\fill}}l*{18}{c}@{}}
\toprule
 & \multicolumn{6}{c}{\pihalf{}} & \multicolumn{6}{c}{OpenVLA-OFT} & \multicolumn{6}{c}{GR00T N1.7} \\
\cmidrule(lr){2-7}\cmidrule(lr){8-13}\cmidrule(lr){14-19}
Metric & \shortstack{Pure\\VLA} & \shortstack{Fixed\\center} & \shortstack{Top20\\random} & Random & \shortstack{Hist.\\best} & \shortstack{Cap.\\(Ours)} & \shortstack{Pure\\VLA} & \shortstack{Fixed\\center} & \shortstack{Top20\\random} & Random & \shortstack{Hist.\\best} & \shortstack{Cap.\\(Ours)} & \shortstack{Pure\\VLA} & \shortstack{Fixed\\center} & \shortstack{Top20\\random} & Random & \shortstack{Hist.\\best} & \shortstack{Cap.\\(Ours)} \\
\midrule
\shortstack[l]{Handoff\\arrival} & \shortstack[c]{---\\{\fontsize{6}{7}\selectfont\strut}} & \shortstack[c]{\textbf{100.0}} & \shortstack[c]{\textbf{100.0}} & \shortstack[c]{99.8} & \shortstack[c]{\textbf{100.0}} & \shortstack[c]{\textbf{100.0}} & \shortstack[c]{---\\{\fontsize{6}{7}\selectfont\strut}} & \shortstack[c]{\textbf{100.0}} & \shortstack[c]{99.8} & \shortstack[c]{99.8} & \shortstack[c]{\textbf{100.0}} & \shortstack[c]{\textbf{100.0}} & \shortstack[c]{---\\{\fontsize{6}{7}\selectfont\strut}} & \shortstack[c]{\textbf{100.0}} & \shortstack[c]{99.8} & \shortstack[c]{99.8} & \shortstack[c]{\textbf{100.0}} & \shortstack[c]{\textbf{100.0}} \\
\midrule
\shortstack[l]{Grasp\\success} & \shortstack[c]{22.0\\{\fontsize{6}{7}\selectfont\strut}} & \shortstack[c]{40.0\\{\fontsize{6}{7}\selectfont [$+18.0$]}} & \shortstack[c]{69.4\\{\fontsize{6}{7}\selectfont [$+47.4$]}} & \shortstack[c]{27.8\\{\fontsize{6}{7}\selectfont [$+5.8$]}} & \shortstack[c]{88.0\\{\fontsize{6}{7}\selectfont [$+66.0$]}} & \shortstack[c]{\textbf{93.8}\\{\fontsize{6}{7}\selectfont [$+71.8$]}} & \shortstack[c]{5.0\\{\fontsize{6}{7}\selectfont\strut}} & \shortstack[c]{10.0\\{\fontsize{6}{7}\selectfont [$+5.0$]}} & \shortstack[c]{38.0\\{\fontsize{6}{7}\selectfont [$+33.0$]}} & \shortstack[c]{16.2\\{\fontsize{6}{7}\selectfont [$+11.2$]}} & \shortstack[c]{60.0\\{\fontsize{6}{7}\selectfont [$+55.0$]}} & \shortstack[c]{\textbf{65.0}\\{\fontsize{6}{7}\selectfont [$+60.0$]}} & \shortstack[c]{0.4\\{\fontsize{6}{7}\selectfont\strut}} & \shortstack[c]{0.0\\{\fontsize{6}{7}\selectfont [$-0.4$]}} & \shortstack[c]{29.6\\{\fontsize{6}{7}\selectfont [$+29.2$]}} & \shortstack[c]{10.4\\{\fontsize{6}{7}\selectfont [$+10.0$]}} & \shortstack[c]{45.6\\{\fontsize{6}{7}\selectfont [$+45.2$]}} & \shortstack[c]{\textbf{46.2}\\{\fontsize{6}{7}\selectfont [$+45.8$]}} \\
\midrule
\shortstack[l]{Transport\\success} & \shortstack[c]{---\\{\fontsize{6}{7}\selectfont\strut}} & \shortstack[c]{39.8} & \shortstack[c]{63.6} & \shortstack[c]{26.4} & \shortstack[c]{86.8} & \shortstack[c]{\textbf{87.4}} & \shortstack[c]{---\\{\fontsize{6}{7}\selectfont\strut}} & \shortstack[c]{10.0} & \shortstack[c]{35.2} & \shortstack[c]{15.6} & \shortstack[c]{\textbf{58.2}} & \shortstack[c]{55.0} & \shortstack[c]{---\\{\fontsize{6}{7}\selectfont\strut}} & \shortstack[c]{0.0} & \shortstack[c]{26.2} & \shortstack[c]{9.2} & \shortstack[c]{\textbf{43.2}} & \shortstack[c]{40.8} \\
\midrule
\shortstack[l]{Full-task\\success} & \shortstack[c]{17.2\\{\fontsize{6}{7}\selectfont\strut}} & \shortstack[c]{39.8\\{\fontsize{6}{7}\selectfont [$+22.6$]}} & \shortstack[c]{63.6\\{\fontsize{6}{7}\selectfont [$+46.4$]}} & \shortstack[c]{26.4\\{\fontsize{6}{7}\selectfont [$+9.2$]}} & \shortstack[c]{\textbf{86.8}\\{\fontsize{6}{7}\selectfont [$+69.6$]}} & \shortstack[c]{86.2\\{\fontsize{6}{7}\selectfont [$+69.0$]}} & \shortstack[c]{5.0\\{\fontsize{6}{7}\selectfont\strut}} & \shortstack[c]{10.0\\{\fontsize{6}{7}\selectfont [$+5.0$]}} & \shortstack[c]{35.2\\{\fontsize{6}{7}\selectfont [$+30.2$]}} & \shortstack[c]{15.6\\{\fontsize{6}{7}\selectfont [$+10.6$]}} & \shortstack[c]{\textbf{56.2}\\{\fontsize{6}{7}\selectfont [$+51.2$]}} & \shortstack[c]{55.0\\{\fontsize{6}{7}\selectfont [$+50.0$]}} & \shortstack[c]{0.0\\{\fontsize{6}{7}\selectfont\strut}} & \shortstack[c]{0.0\\{\fontsize{6}{7}\selectfont [$0.0$]}} & \shortstack[c]{26.2\\{\fontsize{6}{7}\selectfont [$+26.2$]}} & \shortstack[c]{9.2\\{\fontsize{6}{7}\selectfont [$+9.2$]}} & \shortstack[c]{33.2\\{\fontsize{6}{7}\selectfont [$+33.2$]}} & \shortstack[c]{\textbf{37.0}\\{\fontsize{6}{7}\selectfont [$+37.0$]}} \\
\bottomrule
\end{tabular*}}
\end{table*}

\subsection{Handoff Selection and Execution}
\label{sec:capability-planning}
\label{sec:verified-handoff}
The model selects a command from predefined candidates $\mathcal A$ in the calibrated robot-base workspace:
\begin{equation}
a^*=\argmax_{a\in\mathcal A}Q_\theta(x_a,c).
\label{eq:endpoint-selection}
\end{equation}
The controller checks inverse-kinematics reachability for the selected command and executes the approach. It transfers control only after the measured state meets the arrival criterion. The score predicts grasp capability, not dynamic reachability, so scoring does not require screening every candidate trajectory. The VLA's weights and observation interface remain unchanged.

\section{Experiments}
\label{sec:experiments}
\label{sec:results}
We evaluate capability-guided handoff in LIBERO-Object through full-task comparisons, ranking and selection across stored initial states, and ablations of the training objective and selection rule.

\subsection{Experimental Setup}
\label{sec:experimental-setup}
We used upstream LIBERO-fine-tuned checkpoints of \pihalf{}, GR00T N1.7, and OpenVLA-OFT, keeping their parameters frozen throughout the study. We compared six methods: pure VLA, fixed-center handoff, uniform random selection (Random), random selection from the highest-scoring 20\% of candidates (Top-20\% random), historical best fixed points, and capability-guided Top-1 selection. Each policy--method pair received 50 executions in one fixed scene for each of ten LIBERO-Object swap tasks, giving 500 executions per pair and 9,000 in total. Historical best fixed points were chosen separately for each policy and task from collection outcomes.

Within each policy, assisted methods used the same controller, handoff checks, and downstream execution rules. The pipeline combined VLA grasping, motion-controller transport using simulator geometry, and VLA placement within a total budget of 1,000 actions. Transport success required measured controller arrival. Full-task success followed the official environment predicate without an additional gripper-release requirement. Nonfatal transport failures could trigger placement fallback. Comparisons among assisted methods therefore assess handoff selection within a shared pipeline, while comparison with pure VLA assesses the integrated system.

\noindent\textbf{Training protocol.}
Scorers were trained on empirical post-arrival grasp-success rates. Development validation held out nine coarse parent cells, keeping refined points and repetitions with their parent cell. \textit{Evaluation protocols, historical-best baseline selection, and scorer-training details are provided in the Supplementary Materials.}

\KeepSectionSpace{8\baselineskip}
\subsection{Full-Task Performance}
\label{sec:handoff-performance}
\label{sec:baseline-analysis}
\label{sec:discussion}
\begin{figure}[!t]
\centering
\begingroup
\setlength{\tabcolsep}{1pt}
\renewcommand{\arraystretch}{1.05}
\sffamily\fontsize{6.5}{7.2}\selectfont
\begin{tabular}{@{}ccccc@{}}
Approach & Handoff & \shortstack{Grasp\\contact} & \shortstack{Stable\\grasp} & \shortstack{Task\\success}\\[2pt]
\multicolumn{5}{@{}l}{\fontsize{7.5}{8.2}\selectfont\textbf{(a) Ketchup}}\\[2pt]
\includegraphics[width=.19\columnwidth,trim=3.67bp 137.59bp 405.43bp 25.27bp,clip]{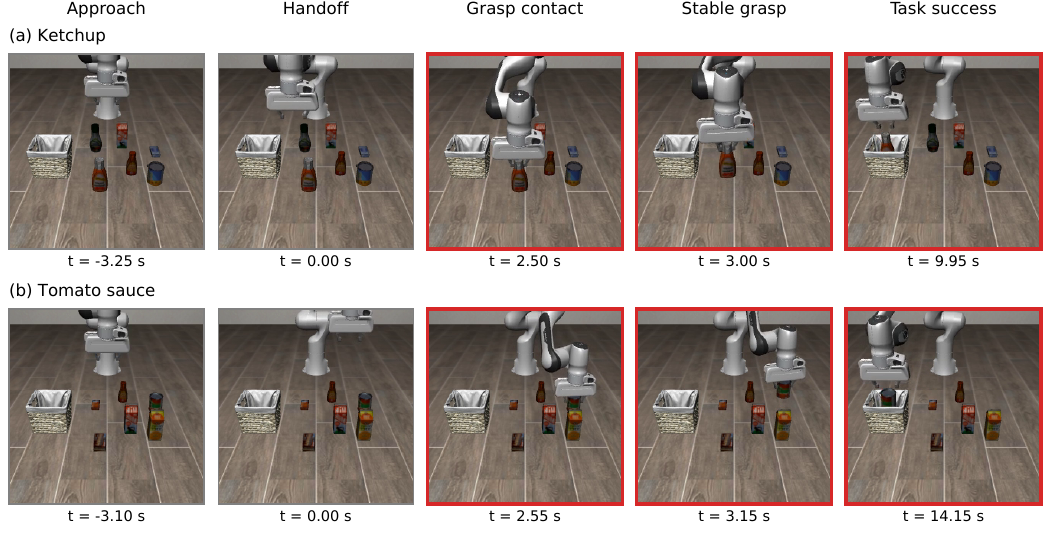} & \includegraphics[width=.19\columnwidth,trim=104.11bp 137.59bp 304.99bp 25.27bp,clip]{figures/fig04_simulation_handoff_examples_image.pdf} & \includegraphics[width=.19\columnwidth,trim=204.55bp 137.59bp 204.55bp 25.27bp,clip]{figures/fig04_simulation_handoff_examples_image.pdf} & \includegraphics[width=.19\columnwidth,trim=304.99bp 137.59bp 104.11bp 25.27bp,clip]{figures/fig04_simulation_handoff_examples_image.pdf} & \includegraphics[width=.19\columnwidth,trim=405.43bp 137.59bp 3.67bp 25.27bp,clip]{figures/fig04_simulation_handoff_examples_image.pdf}\\[-1pt]
$t=-3.25\,\mathrm{s}$ & $t=0.00\,\mathrm{s}$ & $t=2.50\,\mathrm{s}$ & $t=3.00\,\mathrm{s}$ & $t=9.95\,\mathrm{s}$\\[3pt]
\multicolumn{5}{@{}l}{\fontsize{7.5}{8.2}\selectfont\textbf{(b) Tomato sauce}}\\[2pt]
\includegraphics[width=.19\columnwidth,trim=3.67bp 15.19bp 405.43bp 147.67bp,clip]{figures/fig04_simulation_handoff_examples_image.pdf} & \includegraphics[width=.19\columnwidth,trim=104.11bp 15.19bp 304.99bp 147.67bp,clip]{figures/fig04_simulation_handoff_examples_image.pdf} & \includegraphics[width=.19\columnwidth,trim=204.55bp 15.19bp 204.55bp 147.67bp,clip]{figures/fig04_simulation_handoff_examples_image.pdf} & \includegraphics[width=.19\columnwidth,trim=304.99bp 15.19bp 104.11bp 147.67bp,clip]{figures/fig04_simulation_handoff_examples_image.pdf} & \includegraphics[width=.19\columnwidth,trim=405.43bp 15.19bp 3.67bp 147.67bp,clip]{figures/fig04_simulation_handoff_examples_image.pdf}\\[-1pt]
$t=-3.10\,\mathrm{s}$ & $t=0.00\,\mathrm{s}$ & $t=2.55\,\mathrm{s}$ & $t=3.15\,\mathrm{s}$ & $t=14.15\,\mathrm{s}$\\[3pt]
\end{tabular}
\endgroup
\caption{Successful model-selected handoffs with frozen \pihalf{}: (a) ketchup and (b) tomato sauce. Times are relative to verified handoff. Red frames mark VLA-controlled grasping and placement. Motion-controller transport is omitted.}
\label{fig:handoff-examples}
\label{fig:handoff-sequences}
\end{figure}

Assisted methods reached their handoff poses in 99.8--100\% of executions, but subsequent grasp success varied substantially (Table~\ref{tab:overall}). With the controller and downstream rules held fixed, capability-guided selection achieved the highest grasp success for all three policies. Full-task success reached 86.2\%, 55.0\%, and 37.0\% for \pihalf{}, OpenVLA-OFT, and GR00T, exceeding fixed-center handoff by 46.4, 45.0, and 37.0 percentage points and surpassing pure VLA execution. Fixed-center handoff improved on pure VLA for \pihalf{} and OpenVLA-OFT but yielded no successful grasps for GR00T. The endpoint choice therefore mattered even when the controller could reach it.

Random and Top-20\% random selection show how restricting the candidate set affects performance. Restriction to high-score candidates raised full-task success by 37.2, 19.6, and 17.0 percentage points across the three policies. Top-1 selection added 22.6, 19.8, and 10.8 points, with grasp success improving at both steps. Historical best fixed points provide a stronger baseline because they also use policy-specific outcomes. Relative to this baseline, learned selection increased grasp success by 5.8, 5.0, and 0.6 points, while full-task differences were $-0.6$, $-1.2$, and $+3.8$ points. Thus, learned selection improved grasping with small changes in task completion. Both outcome-based approaches substantially exceeded fixed center.

These comparisons separate geometric feasibility, prior outcome evidence, and candidate selection. The high arrival rates make failed approaches an unlikely explanation for the large grasp-success differences among assisted methods. Fixed center tests a common endpoint without policy-specific outcome selection, whereas historical best tests whether a single endpoint chosen from collection outcomes is sufficient. Its strong full-task performance shows that this simple baseline already captures useful policy-specific structure. The learned scorer evaluates alternatives from the current input, while full-task results show no uniform advantage over the historical endpoint.

Capability-guided full-task success remained 7.6, 10.0, and 9.2 points below grasp success. GR00T's historical best point also achieved higher transport success than learned selection (43.2\% versus 40.8\%) but lower full-task success (33.2\% versus 37.0\%). These stage outcomes distinguish favorable grasping conditions from successful completion of the remaining transport and placement. Collisions, object slippage, or other physical-state changes during later execution can still prevent completion. Figure~\ref{fig:handoff-examples} shows two successful model-selected handoffs.

\begin{figure}[!t]
\centering
\begin{subfigure}[t]{.49\columnwidth}
\centering
\pgfmathsetlengthmacro{\plotunit}{\linewidth/126}
\begin{tikzpicture}[x=\plotunit,y=1pt,font=\rmfamily\fontsize{7.5}{8.5}\selectfont]
\path[use as bounding box] (0,-27) rectangle (126,104);
\definecolor{plotAll}{HTML}{3977BD}
\definecolor{plotSampled}{HTML}{28A39E}
\definecolor{plotUnlabeled}{HTML}{9368B5}
\definecolor{plotModel}{HTML}{3977BD}
\definecolor{plotHistorical}{HTML}{D6A14B}
\definecolor{plotCenter}{HTML}{65A69F}
\definecolor{plotRandom}{HTML}{9368B5}
\node[anchor=east,inner sep=1pt,font=\rmfamily\fontsize{7}{8}\selectfont] at (28,0.000) {0};
\node[anchor=east,inner sep=1pt,font=\rmfamily\fontsize{7}{8}\selectfont] at (28,25.000) {20};
\node[anchor=east,inner sep=1pt,font=\rmfamily\fontsize{7}{8}\selectfont] at (28,50.000) {40};
\node[anchor=east,inner sep=1pt,font=\rmfamily\fontsize{7}{8}\selectfont] at (28,75.000) {60};
\node[anchor=east,inner sep=1pt,font=\rmfamily\fontsize{7}{8}\selectfont] at (28,100.000) {80};
\draw[black!65,line width=.45pt] (31,100.000)--(31,0.000)--(125,0.000);
\node[rotate=90,inner sep=0pt] at (5,50.000) {Grasp success (\%)};
\fill[plotAll] (35.40,0.000) rectangle (42.60,51.487);
\fill[plotSampled] (43.40,0.000) rectangle (50.60,58.125);
\fill[plotUnlabeled] (51.40,0.000) rectangle (58.60,43.825);
\node[anchor=north,inner sep=2pt,font=\rmfamily\fontsize{7}{8}\selectfont] at (47,-3) {Top};
\fill[plotAll] (64.40,0.000) rectangle (71.60,17.350);
\fill[plotSampled] (72.40,0.000) rectangle (79.60,20.312);
\fill[plotUnlabeled] (80.40,0.000) rectangle (87.60,14.925);
\node[anchor=north,inner sep=2pt,font=\rmfamily\fontsize{7}{8}\selectfont] at (76,-3) {Middle};
\fill[plotAll] (93.40,0.000) rectangle (100.60,14.488);
\fill[plotSampled] (101.40,0.000) rectangle (108.60,14.763);
\fill[plotUnlabeled] (109.40,0.000) rectangle (116.60,14.688);
\node[anchor=north,inner sep=2pt,font=\rmfamily\fontsize{7}{8}\selectfont] at (105,-3) {Bottom};
\fill[plotAll] (84,92.30) rectangle (88,95.70);
\node[anchor=west,inner sep=1pt,font=\rmfamily\fontsize{6.5}{7.2}\selectfont] at (90,94.00) {All};
\fill[plotSampled] (84,84.80) rectangle (88,88.20);
\node[anchor=west,inner sep=1pt,font=\rmfamily\fontsize{6.5}{7.2}\selectfont] at (90,86.50) {Sampled};
\fill[plotUnlabeled] (84,77.30) rectangle (88,80.70);
\node[anchor=west,inner sep=1pt,font=\rmfamily\fontsize{6.5}{7.2}\selectfont] at (90,79.00) {Unlabeled};
\end{tikzpicture}
\caption{Score-ranked thirds.}
\label{fig:e31-spatial}
\end{subfigure}\hfill
\begin{subfigure}[t]{.49\columnwidth}
\centering
\pgfmathsetlengthmacro{\plotunit}{\linewidth/126}\begin{tikzpicture}[x=\plotunit,y=1pt,font=\rmfamily\fontsize{7.5}{8.5}\selectfont]
\path[use as bounding box] (0,-27) rectangle (126,104);
\definecolor{plotAll}{HTML}{3977BD}
\definecolor{plotSampled}{HTML}{28A39E}
\definecolor{plotUnlabeled}{HTML}{9368B5}
\definecolor{plotModel}{HTML}{3977BD}
\definecolor{plotHistorical}{HTML}{D6A14B}
\definecolor{plotCenter}{HTML}{65A69F}
\definecolor{plotRandom}{HTML}{9368B5}
\node[anchor=east,inner sep=1pt,font=\rmfamily\fontsize{7}{8}\selectfont] at (28,0.000) {0};
\node[anchor=east,inner sep=1pt,font=\rmfamily\fontsize{7}{8}\selectfont] at (28,20.000) {20};
\node[anchor=east,inner sep=1pt,font=\rmfamily\fontsize{7}{8}\selectfont] at (28,40.000) {40};
\node[anchor=east,inner sep=1pt,font=\rmfamily\fontsize{7}{8}\selectfont] at (28,60.000) {60};
\node[anchor=east,inner sep=1pt,font=\rmfamily\fontsize{7}{8}\selectfont] at (28,80.000) {80};
\node[anchor=east,inner sep=1pt,font=\rmfamily\fontsize{7}{8}\selectfont] at (28,100.000) {100};
\draw[black!65,line width=.45pt] (31,100.000)--(31,0.000)--(125,0.000);
\node[rotate=90,inner sep=0pt] at (5,50.000) {Grasp success (\%)};
\fill[plotModel] (34.45,0.000) rectangle (40.05,62.810);
\fill[plotHistorical] (40.95,0.000) rectangle (46.55,62.500);
\fill[plotCenter] (47.45,0.000) rectangle (53.05,33.440);
\fill[plotRandom] (53.95,0.000) rectangle (59.55,23.770);
\node[rotate=30,anchor=north east,inner sep=2pt,font=\rmfamily\fontsize{7}{8}\selectfont] at (47,-3) {All};
\fill[plotModel] (63.45,0.000) rectangle (69.05,61.250);
\fill[plotHistorical] (69.95,0.000) rectangle (75.55,62.500);
\fill[plotCenter] (76.45,0.000) rectangle (82.05,33.440);
\fill[plotRandom] (82.95,0.000) rectangle (88.55,27.740);
\node[rotate=30,anchor=north east,inner sep=2pt,font=\rmfamily\fontsize{7}{8}\selectfont] at (76,-3) {Sampled};
\fill[plotModel] (92.45,0.000) rectangle (98.05,48.440);
\fill[plotHistorical] (98.95,0.000) rectangle (104.55,62.500);
\fill[plotCenter] (105.45,0.000) rectangle (111.05,33.440);
\fill[plotRandom] (111.95,0.000) rectangle (117.55,19.580);
\node[rotate=30,anchor=north east,inner sep=2pt,font=\rmfamily\fontsize{7}{8}\selectfont] at (105,-3) {Unlabeled};
\fill[plotModel] (84,92.30) rectangle (88,95.70);
\node[anchor=west,inner sep=1pt,font=\rmfamily\fontsize{6.5}{7.2}\selectfont] at (90,94.00) {Top-1};
\fill[plotHistorical] (84,84.80) rectangle (88,88.20);
\node[anchor=west,inner sep=1pt,font=\rmfamily\fontsize{6.5}{7.2}\selectfont] at (90,86.50) {Hist. best};
\fill[plotCenter] (84,77.30) rectangle (88,80.70);
\node[anchor=west,inner sep=1pt,font=\rmfamily\fontsize{6.5}{7.2}\selectfont] at (90,79.00) {Center};
\fill[plotRandom] (84,69.80) rectangle (88,73.20);
\node[anchor=west,inner sep=1pt,font=\rmfamily\fontsize{6.5}{7.2}\selectfont] at (90,71.50) {Random};
\end{tikzpicture}
\caption{Selection strategies.}
\label{fig:e31-selection}
\end{subfigure}
\caption{Grasp success across 80 scenes: (a) score-ranked thirds and (b) selection strategies. Sampled and Unlabeled denote previously labeled and unlabeled candidates. Historical best and fixed center are shared references. Random reports expected success.}
\label{fig:ranking-selection}
\end{figure}
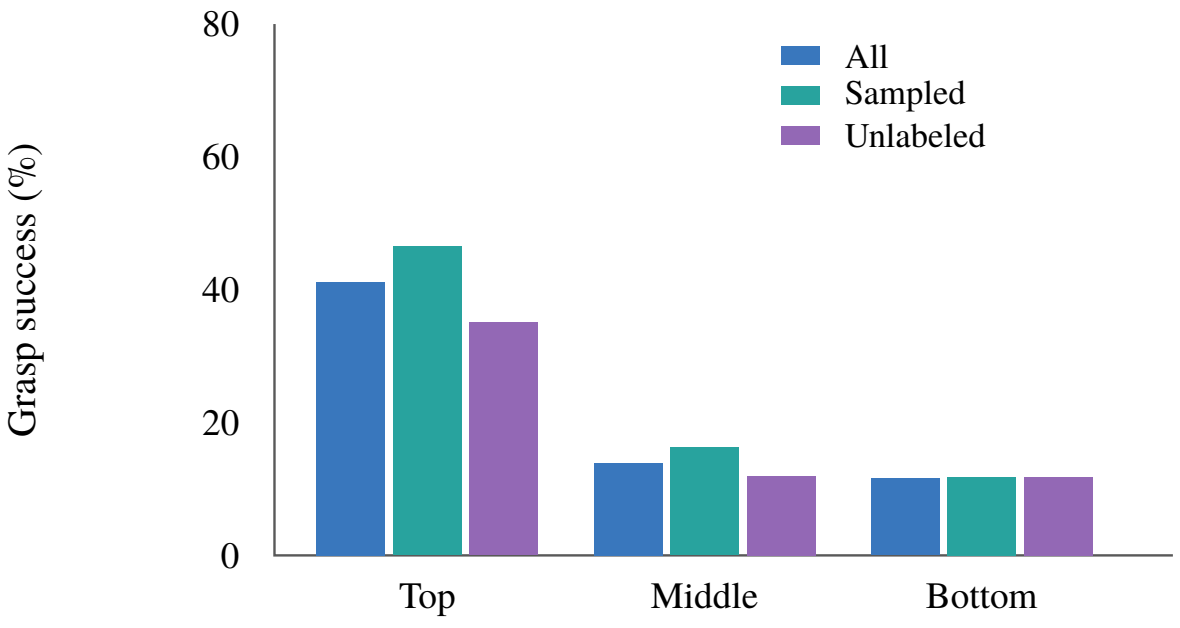
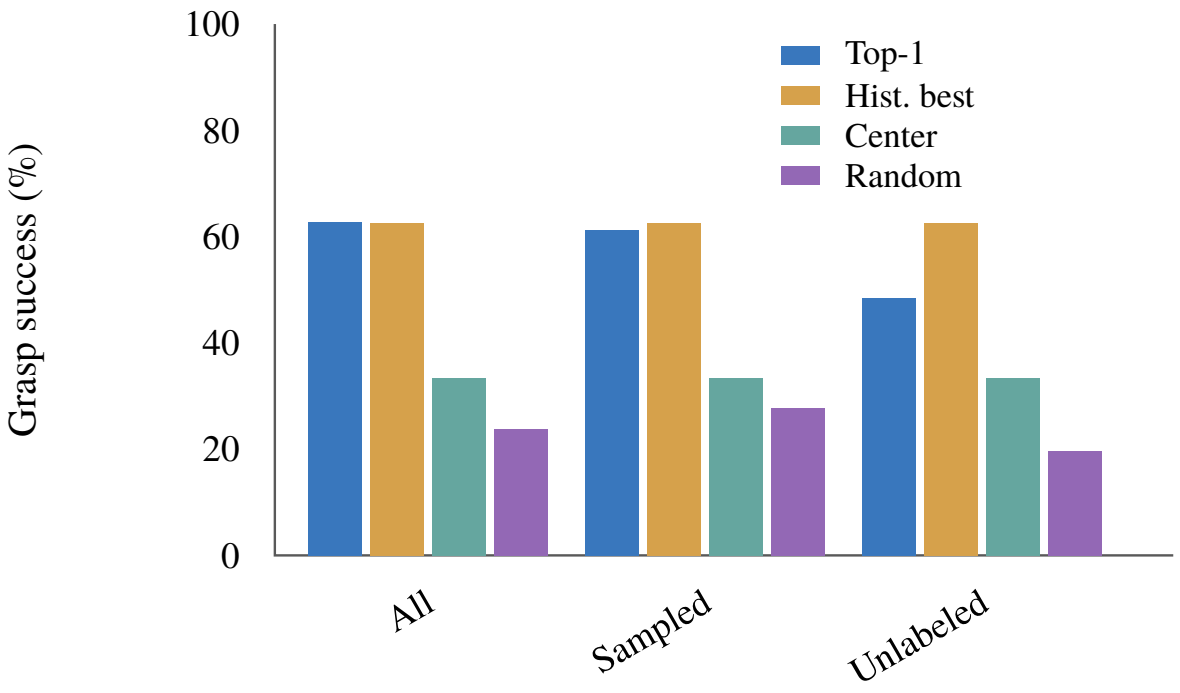
\subsection{Generalization Studies}
\label{sec:generalization}
\label{sec:ranking}
We tested the frozen \pihalf{} scorer on eight unused stored initial states per existing task, giving 80 scenes beyond the collection initial states. Each task shared 30 candidate positions, with four matched policy seeds per position, for 9,600 trials. We evaluated three coordinate sets: All (30 positions), Sampled (15 previously labeled), and Unlabeled (15 previously unlabeled) coordinate sets. Predictions were frozen before execution separately for the 20-scene and 60-scene batches. Every approach reached its handoff pose, and success was defined as a stable target grasp.

This evaluation changes the initial state within the ten existing tasks. It does not test transfer to new task categories. The Sampled--Unlabeled split separately probes reuse of labeled coordinates and selection at coordinates without collected outcome labels. The center and historical best belong to the Sampled set. Their success rates remain common fixed-point references when evaluating Unlabeled, whose candidate pool excludes those coordinates. The Unlabeled scorer must therefore choose an alternative position rather than recover the historical-best reference point, which matters when interpreting the performance gap.

\paragraph{Capability ranking.}
We ranked candidates within each scene and coordinate set and divided them into equal thirds (Fig.~\ref{fig:ranking-selection}\subref{fig:e31-spatial}). Grasp success was 41.19\%, 13.88\%, and 11.59\% from top to bottom. The top third also exceeded the bottom for Sampled (46.50\% versus 11.81\%) and Unlabeled coordinates (35.06\% versus 11.75\%, with 11.94\% in the middle third). Across scenes, the top third outperformed the bottom in 70/80 cases (87.5\%), with three ties and seven reversals (Table~\ref{tab:e31-rank-scenes}). The scorer therefore identified favorable groups across most initial states, although the reversals and near-equal middle and bottom rates for Unlabeled show where its ordering was less informative. Task IDs 1--10 in the table denote alphabet soup, cream cheese, salad dressing, BBQ sauce, ketchup, tomato sauce, butter, milk, chocolate pudding, and orange juice, respectively.

The thirds analysis measures whether high scores identify a favorable portion of the workspace, whereas Top-1 evaluation measures the outcome of the single command that would be executed. Top-1 need not identify the best candidate in every scene. The seven reversals qualify the aggregate ordering. These tests evaluate ranking and selection utility, rather than calibration of absolute success probabilities.

\begin{table}[!t]
\centering
\caption{Scene-level top--bottom grasp-success differences (percentage points) for All candidates. Each third contains ten positions evaluated with four matched seeds. S1--S8 identify scenes within each task. H/T/L count positive, zero, and negative differences.}
\label{tab:e31-rank-scenes}
\footnotesize
\setlength{\tabcolsep}{2.2pt}
\renewcommand{\arraystretch}{1.08}
\begin{tabular*}{\columnwidth}{@{\extracolsep{\fill}}crrrrrrrrc@{}}
\toprule
Task & S1 & S2 & S3 & S4 & S5 & S6 & S7 & S8 & H/T/L\\
\midrule
1 & 10 & 7.5 & 12.5 & 32.5 & 15 & 25 & 27.5 & 35 & 8/0/0\\
2 & 70 & 80 & 90 & 40 & 47.5 & 35 & 65 & 90 & 8/0/0\\
3 & 10 & 10 & 7.5 & 7.5 & 0 & 10 & 10 & 10 & 7/1/0\\
4 & -30 & 50 & -37.5 & 70 & 80 & 20 & -30 & 90 & 5/0/3\\
5 & 20 & 0 & 20 & 0 & 2.5 & 12.5 & 22.5 & 12.5 & 6/2/0\\
6 & -60 & 35 & 80 & 20 & 100 & -70 & -60 & 2.5 & 5/0/3\\
7 & 30 & 45 & 22.5 & 70 & 72.5 & 27.5 & 55 & 52.5 & 8/0/0\\
8 & 7.5 & 30 & 30 & 5 & 5 & 30 & 20 & 25 & 8/0/0\\
9 & -15 & 17.5 & 25 & 30 & 30 & 20 & 27.5 & 27.5 & 7/0/1\\
10 & 77.5 & 75 & 62.5 & 80 & 87.5 & 65 & 60 & 72.5 & 8/0/0\\
\midrule
\multicolumn{9}{@{}l}{All 80 scenes} & 70/3/7\\
\bottomrule
\end{tabular*}
\end{table}

\paragraph{Grasp success after model-based selection.}
Top-1 and fixed-point methods each used 320 evaluations. On All, Top-1 achieved 201/320 successful grasps (62.81\%), one more than the historical best fixed point (200/320, 62.50\%). Fixed center achieved 107/320 (33.44\%), and uniform random selection had an expected success rate of 23.77\% (Fig.~\ref{fig:ranking-selection}\subref{fig:e31-selection}). Top-1 achieved 196/320 (61.25\%) on Sampled and 155/320 (48.44\%) on Unlabeled, compared with uniform-random expectations of 27.74\% and 19.58\%. It exceeded fixed center and uniform random in all three sets and remained close to the historical best on All and Sampled. On Unlabeled, it selected useful previously unlabeled positions across different initial states, but its success rate was lower than the common historical-best reference.

Top-1 and historical best differed by only one grasp on All. The clearer gains were over fixed center and uniform random selection. The scorer identifies favorable candidates, including previously unlabeled positions, while historical best remains competitive on these existing tasks. \textit{Scene-generalization protocols and rank-concordance calculations are provided in the Supplementary Materials.}

\subsection{Ablation Studies}
\label{sec:ablations}
\paragraph{Selection-strategy ablation.}
We held the scorer and \pihalf{} fixed to compare uniform random selection from all 405 candidates, random selection from the top 81 (20\%), and highest-score selection. The three strategies used the same ten fixed scenes, matched policy seeds, and controller, isolating the effects of restricting the candidate set and choosing its highest-scoring point.

\BeforeInlineTable
\begin{minipage}{\columnwidth}
\centering
\captionsetup{hypcap=false}
\captionof{table}{Handoff-selection ablation with a fixed scorer and frozen \pihalf{}. Rates (\%) use 100 executions per strategy. Highest-score results reuse the prespecified subset of the main evaluation.}
\label{tab:selection-ablation}
\footnotesize
\setlength{\tabcolsep}{3pt}
\renewcommand{\arraystretch}{1.15}
\begin{tabular*}{\columnwidth}{@{\extracolsep{\fill}}lrrrr@{}}
\toprule
Selection & Arrival & Grasp & Transport & Full task\\
\midrule
Full-domain random & 99 & 31 & 29 & 29\\
Top-20\% random & 100 & 68 & 65 & 65\\
Highest score (reused) & 100 & 94 & 88 & 88\\
\bottomrule
\end{tabular*}
\end{minipage}
\AfterInlineTable

Arrival rates were similar at 99--100\% (Table~\ref{tab:selection-ablation}), while restricting random selection to the top-scoring 20\% raised grasp success from 31\% to 68\% and full-task success from 29\% to 65\%. These gains of 37 and 36 percentage points show that the retained set contains multiple favorable handoff options, since selection within it remains random.

Selecting the highest-scoring candidate further raised grasp success to 94\% and full-task success to 88\%, gains of 26 and 23 percentage points over region-restricted random selection. Scores therefore served two purposes in this experiment: identifying a favorable candidate set and guiding the final choice within it. Both steps improved grasping and task completion.

\paragraph{Training-objective ablation.}
With frozen \pihalf{}, we compared classification-only, ranking-only, and joint classification--\allowbreak ranking training while holding all other training and evaluation settings fixed (Table~\ref{tab:objective-ablation}). The 80-scene evaluation used the original 30-candidate protocol and reports means over three training seeds, together with cross-seed selection agreement. These means are distinct from the single-head results in Sec.~\ref{sec:generalization}. The full-task evaluation used 500 executions per objective.

Classification fits candidate-level success rates, whereas ranking supervises within-scene preferences. Their combination can therefore change both the broad ordering and the identity of the selected endpoint. Cross-seed agreement measures consistency of the selected candidate across training seeds. Ranking-only training achieved the highest agreement, but this remained below 40\%. High selection success therefore coexisted with substantial variation in the chosen endpoint.

\BeforeInlineTable
\begin{minipage}{\columnwidth}
\centering
\captionsetup{hypcap=false}
\captionof{table}{Training-objective ablation with frozen \pihalf{}. All rates are percentages. Full-task evaluation counts are shown in parentheses. Bold marks the highest value for each metric.}
\label{tab:objective-ablation}
\footnotesize
\setlength{\tabcolsep}{3pt}
\renewcommand{\arraystretch}{1.12}
\begin{tabular*}{\columnwidth}{@{\extracolsep{\fill}}lrrr@{}}
\toprule
Metric & Cls. & Rank. & Cls.+Rank.\\
\midrule
\multicolumn{4}{l}{\textit{80-scene evaluation}}\\
Selection grasp & 57.19 & \textbf{69.90} & 61.15\\
Rank concordance & 79.95 & \textbf{86.67} & 80.75\\
Cross-seed agreement & 20.42 & \textbf{37.50} & 17.92\\
\midrule
\multicolumn{4}{l}{\textit{Full-task evaluation}}\\
Grasp success & \shortstack[r]{79.00\\(395/500)} & \shortstack[r]{90.00\\(450/500)} & \shortstack[r]{\textbf{93.80}\\(469/500)}\\
Task success & \shortstack[r]{73.20\\(366/500)} & \shortstack[r]{85.80\\(429/500)} & \shortstack[r]{\textbf{86.20}\\(431/500)}\\
\bottomrule
\end{tabular*}
\end{minipage}
\AfterInlineTable

Ranking-only training led all three 80-scene metrics, exceeding classification-only and joint training in selection grasp success by 12.71 and 8.75 percentage points. Joint training achieved the highest observed grasp and task success in the full-task evaluation. It exceeded classification-only training by 14.8 and 13.0 points, respectively. Compared with ranking-only training, it yielded 19 additional grasps but only two additional task completions in 500 executions, gains of 3.8 and 0.4 points. The objective thus affected the two evaluations differently. Ranking alone performed best on the 80-scene metrics, while joint training increased full-task grasp success with little change in task completion relative to ranking alone.

\KeepSectionSpace{10\baselineskip}
\section{Conclusion}
The endpoint of motion control shapes the conditions under which a frozen VLA begins manipulation. Our controlled rollouts show that grasp capability varies across reachable handoff positions. This spatial dependence is consistent with a policy whose training data shape the states from which it can act reliably. Capability-guided handoff learns candidate scores from recorded grasp outcomes and selects a pose before execution, without modifying the downstream policy. Across three VLA models, it improved grasp and full-task success over fixed-center handoff and pure VLA execution. Compared with historical best fixed points, it achieved higher grasp success with small differences in full-task performance, consistent with its grasp-supervised objective. Later collisions or object slippage can still prevent a successful grasp from becoming a completed task. The scorer also distinguished favorable candidates across different scene initializations and selected useful previously unlabeled positions. Extending supervision to transport and placement could align handoff selection more closely with task completion. Evaluation on new tasks would further test whether the observed spatial structure extends beyond the studied task set. Together, these findings support combining geometric reachability with policy-specific grasp capability when deciding where to transfer control to a VLA.

\label{page:main-end}
\FloatBarrier
{\small\bibliographystyle{ieeenat_citationorder}\bibliography{references}}
\clearpage
\phantomsection\addcontentsline{toc}{section}{Supplementary Material}
{\sffamily\footnotesize\color{quiet}Where Should VLA Policies Take Over?\par}
\vspace{4pt}{\LARGE\sffamily\bfseries\color{ink}Supplementary Material\par}\vspace{12pt}
\appendix
\setcounter{figure}{0}\setcounter{table}{0}\setcounter{equation}{0}
\renewcommand{\thefigure}{S\arabic{figure}}\renewcommand{\thetable}{S\arabic{table}}\renewcommand{\theequation}{S\arabic{equation}}
\section{Real-Robot Experiments}
\label{app:real}
\label{sec:real-world}
\begin{figure}[!htb]
\centering
\includegraphics[width=\textwidth]{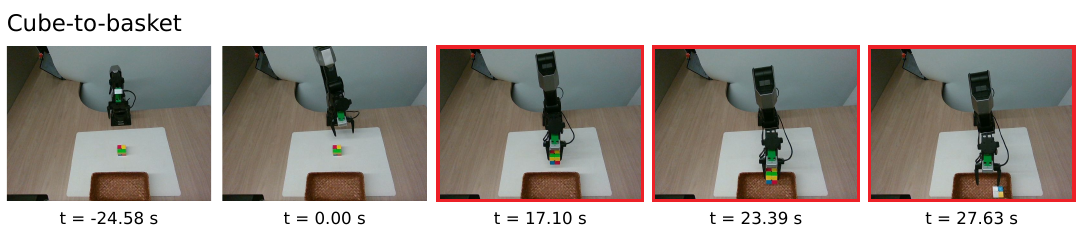}
\caption{Model-selected cube-to-basket execution with LoRA-adapted \pihalf{} on the R1 Lite. Times are relative to verified handoff. Red frames mark VLA-controlled grasping and placement.}
\label{fig:real-robot-sequence}
\end{figure}

We tested cube-to-basket handoff on the right arm of an R1 Lite using LoRA-adapted \pihalf{}, fixed across selection methods. This supplementary experiment tests the handoff-selection principle with a separate joint-only classifier trained on full-task outcomes, rather than the visual grasp-success scorer evaluated in the main paper. Figure~\ref{fig:real-robot-sequence} illustrates a representative successful execution.

\subsection{Policy Adaptation and Deployment}
The R1 Lite policy adaptation uses 209 demonstrations and 125,905 frames of cube-to-basket and orange-block stacking. The saved configuration specifies LoRA rank and alpha 16, zero dropout, a frozen visual encoder, learning rate $10^{-4}$, batch size eight, and four gradient-accumulation microsteps. Its schedule specifies 78,696 training microsteps, a 2,360-step warmup, and a decay length of 78,696. These are configuration values, not verified optimizer-update counts.

Policy observations contain third-person and wrist RGB images, six arm joints, gripper state, and task text. Each call predicts 50 actions and executes ten in two groups of five at a nominal 30\,Hz. This deployment schedule differs from the five-action setting in the saved training configuration.

\subsection{Capability Model Training}
The six joint features are standardized before fitting a Gaussian process classifier with a unit-amplitude isotropic RBF kernel, no continuous kernel optimization, and natural class proportions. One of 40 training executions began from home instead of the intended handoff point and is excluded from both model fitting and region-rate estimation, leaving 39 executions with ten successes. Twenty feature vectors use the last held sample before handoff, while the other 19 use the first episode sample.

Outer validation holds out each nominal point. Inner four-fold grouped validation selects the RBF length scale from $\{0.5,1,2,4\}$. The final scale is 2.0, refitted on all 39 records without independent probability calibration. Training uses measured joints, whereas offline selection scores target joint commands and freezes the choices before execution.

\subsection{Candidates and Paired Comparison}
In each of four regions, five stored configurations each anchor four candidates. The second endpoint is sampled from the anchor's three nearest same-region neighbors in joint space, and $q=(1-t)q_a+tq_b$ with $t\in[0.2,0.8]$ and seed 20261116, giving 80 candidates. Candidates must be at least 0.02\,rad in joint L2 distance and 5\,mm in gripper-frame position from nominal or measured training configurations, and at least 2\,mm apart from one another. Gripper positions are relative to the right-arm base. Screening uses only robot geometry, joint limits, regions, and distances.

Evaluation comprises 40 retained executions, with 20 per method under the same experimental conditions and a fixed policy and scorer. Each test group shares eight candidates, two per region. Baseline sampling is restricted to the highest-success training region. The capability model maximizes score, breaking ties by candidate index. Baseline sampling and execution order use seeds 20261117 and 20261118. Method order is balanced, and each execution uses a separate reset, including when both methods select the same point. 

\subsection{Reset and Outcome Protocol}
Each execution manually resets the objects and robot, with an open gripper and no target contact. Before approach, each joint must be within 0.08\,rad of home and the gripper reading at least 85 SDK units. Handoff requires joint errors $\leq0.03$\,rad and gripper error within three SDK units for 0.5\,s.

Operators label success when the cube remains in the basket with the gripper released within 1,200 policy steps, without a disqualifying collision or intervention. Stop reasons are recorded separately from task labels. Two executions using model-based selection were interrupted by observation or communication faults and have no task labels. Same-point retries provide the retained outcomes. This was a runtime decision, not a prespecified exclusion rule. Four recorded stop-response parsing anomalies remain included.

\subsection{Handoff-Selection Results}
Highest-score selection succeeded in 15/20 trials (75\%), compared with 11/20 (55\%) for best-region random selection (Table~\ref{tab:real-world-results}). The 20-percentage-point difference provides preliminary evidence that learned outcome estimates can guide handoff selection on this physical task. Twenty trials per method on a single task do not establish an advantage across tasks or platforms.

\begin{table}[!htb]
\centering
\caption{Cube-to-basket success with fixed LoRA-adapted \pihalf{}. Each method uses 20 retained trials under the same conditions. The baseline samples within the highest-success training region.}
\label{tab:real-world-results}
\small
\setlength{\tabcolsep}{5pt}
\renewcommand{\arraystretch}{1.08}
\begin{tabular}{lrr}
\toprule
Selection method & Successes & Success rate \\
\midrule
Best-region random & 11/20 & 55\% \\
Highest score (Capability) & 15/20 & \textbf{75\%} \\
\bottomrule
\end{tabular}
\end{table}

\section{Capability Regions and Scorer Training}
\label{app:training}

\subsection{Workspace and Sampling}
\label{app:region}
The robot-base workspace is $x\in[0.32,0.64]$, $y\in[-0.32,0.32]$, and $z\in[0.12,0.36]$\,m, partitioned into $3\times5\times3$ cells. The gripper has a fixed downward quaternion $(\sqrt{0.5},\sqrt{0.5},0,0)$ in $(x,y,z,w)$ order. Algorithm~\ref{alg:candidate-sampling} places candidates at cell centers and at all eight quarter-cell offsets around refined centers. Refining six cells gives 93 positions per task, while refining all 45 gives the 405-position deployment pool. Selection applies no ground-truth feasibility mask or post-failure resampling.

\par\medskip
\noindent\begin{minipage}{\columnwidth}
\refstepcounter{samplingalgorithm}\label{alg:candidate-sampling}
\small
\begin{tabular}{@{}r@{\hspace{0.75em}}p{\dimexpr\linewidth-2.25em\relax}@{}}
\toprule
\multicolumn{2}{@{}l@{}}{\textbf{Algorithm~\thesamplingalgorithm}\quad Coarse-to-Fine Candidate Sampling}\\
\midrule
\multicolumn{2}{@{}l@{}}{\textbf{Input:} Workspace $\mathcal W$, grid resolution $N$,}\\
\multicolumn{2}{@{}l@{}}{\hspace{2.8em}fixed orientation $R$, refinement cells $\mathcal S$}\\
\multicolumn{2}{@{}l@{}}{\textbf{Output:} Candidate pose set $\mathcal A$}\\[2pt]
1: & $\mathcal G\gets\operatorname{Partition}(\mathcal W,N)$\\
2: & $\mathcal A\gets\{(\operatorname{Center}(g),R):g\in\mathcal G\}$\\
3: & \textbf{for each} cell $g\in\mathcal S$ \textbf{do}\\
4: & \quad $p\gets\operatorname{Center}(g)$; $\Delta\gets\operatorname{CellSize}(g)$\\
5: & \quad \textbf{for each} $\epsilon\in\{-1,+1\}^{3}$ \textbf{do}\\
6: & \qquad $p'\gets p+\epsilon\odot\Delta/4$\\
7: & \qquad $\mathcal A\gets\mathcal A\cup\{(p',R)\}$\\
8: & \quad \textbf{end for}\\
9: & \textbf{end for}\\
10: & \textbf{return} $\mathcal A$\\
\bottomrule
\end{tabular}
\end{minipage}

For \pihalf{}, each coarse position receives four initial continuations. Refinement selects two cells with the highest success rates, two remaining cells with the largest differences from face-adjacent cells, and two remaining cells sampled without replacement using a fixed seed. Cell index breaks ties. Zero neighbor differences trigger farthest-point coverage before random completion. The six selected centers receive four extra repetitions each, the 48 fine positions receive four each, and the three best fine positions receive eight extra repetitions each, totaling 420 attempts per task.

GR00T uses the same positions and repetition schedule with its own outcomes. OpenVLA-OFT selects up to two positive coarse cells in index order, fills shortages by farthest-point coverage (starting at the workspace center if none are positive), adds cells with differently labeled face neighbors until four cells are selected, and completes six cells by coverage. Each position receives one training continuation. Its separate repeatability audit does not increase training weights.

\paragraph{Spatial measurements.}
The alphabet-soup and ketchup plots in the main paper use the same downward orientation and continuation criterion, with four policy seeds at each of 93 sampled positions. The three coarse height levels are 0.16, 0.24, and 0.32\,m. Point values represent measured grasp-success fractions. Shading and dashed contours are exploratory fits, and gray areas are outside sampled support. The fitted background does not provide additional rollout observations or training labels. The collection schedule above separately specifies the additional repetitions used for empirical training labels.

\subsection{Data, Labels, and Validation}
\pihalf{} and GR00T each provide 4,200 attempts, 4,188 eligible continuations, and 927 aggregated candidate records. OpenVLA-OFT provides 930 attempts and 928 eligible records. GR00T has 474 successful and 3,714 unsuccessful eligible continuations. Its 12 excluded attempts exhausted the 500-action approach budget without arrival and executed no VLA actions. They are unlabeled, not grasp failures.

The nine validation parent cells have zero-based indices $[1,4,5,21,22,29,31,40,44]$, selected by a label-independent random permutation with seed 20261110. Refined points and repetitions stay with their parent. The training/validation counts are 725/202 for \pihalf{} and GR00T and 702/226 for OFT. This is a spatial development split within known scenes. The final refit includes the validation candidates.

\subsection{Policy Interfaces and Scoring Head}
All policies use BF16 inference. \pihalf{} predicts 50 actions, executes ten, and uses ten flow-integration steps. OpenVLA-OFT uses scaled dot-product attention and predicts and executes eight seven-dimensional actions. GR00T uses a padded horizon of 40, decodes 16 actions, executes eight, and performs four denoising steps.

The \pihalf{} contextual prefix contains 781 or 782 tokens of dimension 2048. GR00T's pre-action-head backbone output contains 146--148 tokens of dimension 2048. Both encode images and language, with measured joints entering the numeric branch. OFT uses 56 final-layer action-query tokens of dimension 4096, already incorporating images, language, and proprioception.

Each context token is projected to width 128. The 18-dimensional numeric input has four components: seven arm joints, two gripper joints, three candidate-position coordinates, and the first two rotation-matrix columns. A linear layer and GELU map it to a width-128 query. Four-head attention with zero dropout produces the context response. Its concatenation with the query passes through a $256\!\rightarrow\!64\!\rightarrow\!1$ head with GELU between the two linear layers.

\subsection{Optimization and Model Selection}
The scorer uses float32, AdamW with learning rate $10^{-3}$ and weight decay $10^{-4}$, gradient clipping at 1, and $\lambda=0.2$ in Eq.~\ref{eq:loss}. Each task's full candidate set forms one batch with equal candidate weights. Ten task gradients are accumulated with weight $1/10$ each, giving one optimizer update per epoch.

Development training runs for 200 epochs under seeds 20261110, 20261111, and 20261112. Each seed selects the epoch with the lowest task-macro validation BCE, retaining the earlier epoch in a tie. The median selected epoch determines the full-data refit length (Table~\ref{tab:training-epochs}). Refits start from fresh initializations. Deployment uses the prespecified seed 20261110 without ensembling. Normalization uses only development training data, then all data for refitting. Scales below $10^{-6}$ are replaced by 1.

\begin{table}[!htb]
\centering
\caption{Development epochs and full-data refit lengths. Triples follow seeds 20261110, 20261111, and 20261112. The median selected epoch determines the refit length.}
\label{tab:training-epochs}
\small
\begin{tabular}{lrr}
\toprule
Policy & Best development epochs & Refit epochs\\
\midrule
\pihalf{} & 70 / 58 / 55 & 58\\
GR00T N1.7 & 96 / 65 / 72 & 72\\
OpenVLA-OFT & 110 / 46 / 139 & 110\\
\bottomrule
\end{tabular}
\end{table}

\subsection{Training-Objective Ablation}
\label{app:objective-ablation}
The training-objective ablation uses frozen \pihalf{} and the same data, scorer architecture, and training and evaluation settings, changing only the loss terms. Classification-only and ranking-only training retain their respective loss terms from Eq.~\ref{eq:loss}, while joint training uses both terms. The 80-scene results use the original 30-candidate protocol and report means over three training seeds. Training seeds vary the scorer initialization and are distinct from the four policy seeds used to evaluate each scene--candidate pair.

The single deployed head in the generalization study and the three-seed mean in this ablation are different summaries. In particular, the joint objective's 61.15\% selection grasp rate is a three-seed mean, whereas 62.81\% is the single-head result on All candidates. Neither value replaces the other. The full-task evaluation reports 500 executions per objective, using the grasp and full-task criteria below. These execution counts are separate from the averaging over training seeds in the 80-scene evaluation.

\section{Simulation Execution and Supplementary Results}
\label{app:sim-results}

\subsection{Execution Criteria and Budgets}
\label{app:execution}
\paragraph{Environment and arrival.}
The Panda arm uses operational-space pose control at 20\,Hz with $256\times256$ third-person and wrist RGB images. Seven action dimensions specify translation, rotation, and gripper commands in $[-1,1]$, with translation and rotation scales of 0.05 and 0.5. Arrival requires position error $\leq0.01$\,m, orientation error $\leq5^\circ$, linear speed $\leq0.02$\,m/s, and angular speed $\leq0.1$\,rad/s for three consecutive observations. Speeds use adjacent 0.05\,s intervals. Handoff clears the action queue and grasp-stability counter. Grasping during approach does not yield an eligible VLA continuation label.

\paragraph{Grasp and transport.}
Stable grasp requires both fingers to contact only the target, no nonrobot support or contact between the target and other objects, no other robot contact prohibited by the labeling rule, and a lift of at least 0.03\,m above the pre-approach height, all sustained for five observations. Transport uses the same arrival thresholds and ends on target loss or prohibited contact. Nonfatal planning, inverse-kinematics, trajectory-budget, or arrival failures may trigger VLA placement fallback. Transport success therefore requires measured arrival, not merely entry into placement. Placement clears the action queue and checks the official environment success predicate at every step.

\paragraph{Budgets and denominators.}
Collection and the 80-scene grasp evaluation allow up to 500 approach actions and 500 VLA actions, stopping at stable grasp. Full-task and selection-strategy evaluations share a total budget of 1,000 actions. Approach, grasp, and transport each have a 500-action cap, subject to the remaining total, and placement uses the remainder. All main-table stage rates include every execution, including approach failures, with 500 per policy--method pair and 50 per task. Pure VLA has no separate handoff-arrival or controller-transport stage.

The main table compares six methods for each of three frozen policies: pure VLA, fixed-center handoff, Random, Top-20\% random, historical best fixed points, and capability-guided Top-1 selection. Each policy--method pair contains 50 executions in each of ten fixed task scenes, totaling 500 per pair and 9,000 across the main table. These totals describe the main comparison, not an additional set of runs for every analysis that reuses its records.

\subsection{Historical Baseline and Evaluation Pairing}
\label{app:historical}
The historical endpoint for each policy and task is selected from eligible collection outcomes, ordered by success fraction $s/n$, then larger $n$, smaller squared distance to the workspace center $(0.48,0,0.24)$\,m, and candidate index. Tasks without any positive labels remain included: one-based tasks 3, 5, and 9 for OFT and task 7 for GR00T. Their selected points have no historical success evidence. Thirty engineering pilot runs are excluded from formal evaluation.

Historical-point and capability-guided executions share task/repeat initial states and policy seeds. The \pihalf{} and GR00T evaluation seeds are separate from collection seeds. OFT instead reuses one task-fixed seed for collection and evaluation. Its 50 repetitions per task are not independent policy-seed samples. Final test outcomes do not enter historical selection. 

\subsection{New Initial States and Candidate Sets}
\label{app:new-scenes}
The eight initial states per task in Table~\ref{tab:initial-state-ids} retain the existing task definitions and assets, without added camera or initial-joint perturbations. Selection excludes indices 0--9 and states used in prior training, validation, testing, or pilot runs. A task-specific random permutation is filtered for previously used states and duplicates. The first eight remaining states are taken. Each execution restores its stored state within absolute tolerance $10^{-10}$ and zero relative tolerance, then performs ten zero-motion, open-gripper settling actions. State, images, and arm/gripper readings are checked against those used for prediction.

\begin{table}[!htb]
\centering
\caption{Initial-state indices for the 80-scene evaluation, with eight stored states per task. Task IDs are zero-based. Sorted indices do not indicate execution order.}
\label{tab:initial-state-ids}
\small
\begin{tabular}{cl}
\toprule
Task & Initial-state indices\\
\midrule
0 & 11, 14, 22, 24, 27, 35, 40, 43\\
1 & 12, 21, 22, 23, 25, 26, 30, 35\\
2 & 14, 16, 27, 42, 45, 47, 48, 49\\
3 & 17, 27, 29, 33, 38, 44, 46, 49\\
4 & 11, 15, 27, 31, 33, 35, 42, 45\\
5 & 30, 32, 33, 34, 39, 41, 45, 49\\
6 & 10, 14, 26, 28, 29, 35, 38, 39\\
7 & 10, 13, 14, 15, 19, 24, 38, 43\\
8 & 15, 21, 30, 32, 36, 41, 45, 46\\
9 & 14, 21, 22, 24, 34, 41, 42, 49\\
\bottomrule
\end{tabular}
\end{table}

Each task shares 30 coordinates across its eight states. The 15 labeled points contain the center and historical best point, with the remaining labeled points chosen by deterministic farthest-point coverage. These include former validation candidates, since the deployed scorer was refitted on all collection data. The other 15 come from the 405-point pool after excluding previously labeled and historically recorded candidates, including some planned candidates. Coverage maximizes minimum squared distance normalized by workspace widths $[0.32,0.64,0.24]$, with a fixed permutation breaking ties. Each scene--candidate pair uses four matched policy seeds. Predictions are frozen separately before the 20-scene and 60-scene batches. The scorer is not retrained on their outcomes.

\subsection{Ranking Statistics and Selection Protocol}
Positions are divided into equal score-ranked thirds within each scene and coordinate set: ten per group overall and five per labeled or unlabeled subset. Ranking concordance compares successful and unsuccessful candidates within matched scene--seed groups, credits score ties by one half, and averages valid groups within scenes and then tasks. Single-outcome groups are excluded. Concordance is 78.01\% overall, 79.18\% for previously labeled coordinates, and 72.61\% for unlabeled coordinates. Table~\ref{tab:e31-rank-scenes} in the main paper gives the per-scene differences. Reversals occur in three BBQ-sauce scenes, three tomato-sauce scenes, and one chocolate-pudding scene.

\paragraph{Selection statistics across initial states.}
All, Sampled, and Unlabeled contain 30, 15, and 15 positions per scene, respectively. Top-1 selects the highest-scoring position within the relevant set before execution outcomes are inspected. Each selected position contributes four policy-seed outcomes, giving $80\times4=320$ evaluations per selection rule. The center and historical best point belong to Sampled. Their rates remain common fixed-point references for all three sets, including Unlabeled, whose selectable candidates exclude those points.

Random in the generalization figure is the expected success of uniform selection over the corresponding coordinate set, computed from the evaluated candidates rather than from an additional random-selection rollout set. If $\hat p_j(a)$ is the mean grasp outcome over the four policy seeds for candidate $a$ in scene $j$, this expectation is
\[
\widehat p_{\mathrm{random}}(U)
=\frac{1}{80}\sum_{j=1}^{80}
\frac{1}{|\mathcal A_{j,U}|}\sum_{a\in\mathcal A_{j,U}}\hat p_j(a),
\]
where $U$ denotes All, Sampled, or Unlabeled. Equal scene counts per task make this scene average equal to the task-macro average. This expectation differs from the observed Random execution rates in the main full-task table.

\paragraph{Selection-strategy comparison.}
\label{app:selection}
Random selects uniformly from the full 405-position pool, while Top-20\% random selects uniformly from its 81 highest-scoring positions. Capability-guided Top-1 selects the highest-scoring position. The main table reports 500 executions per policy--method pair across three policies.

The selection-strategy ablation in Table~\ref{tab:selection-ablation} uses frozen \pihalf{} and a fixed scorer, with ten executions per task and 100 per strategy. It shares the ten fixed scenes, matched policy seeds, controller, and 1,000-action total budget across strategies. Its random rules sample with replacement, without reachability filtering or resampling after failure. The highest-score arm reuses the first ten repetitions per task from Table~\ref{tab:overall}, prespecified before random-selection runs. Thus, the 100-execution ablation and the 500-execution main comparison have different reporting denominators. Reused highest-score outcomes are not additional independent executions.

\end{document}